\documentclass[letterpaper]{article} 
\usepackage{aaai2027} 
\usepackage[hyphens]{url}  
\usepackage{graphicx} 
\usepackage{natbib} 
\usepackage{caption}
\usepackage{algorithm}
\usepackage{algorithmic}

\usepackage{newfloat}
\usepackage{listings}
\DeclareCaptionStyle{ruled}{labelfont=normalfont,labelsep=colon,strut=off} 
\floatstyle{ruled}
\newfloat{listing}{tb}{lst}{}
\floatname{listing}{Listing}

\usepackage{booktabs}
\usepackage{amsfonts} 
\usepackage{amsmath}
\usepackage{multirow}
\usepackage{xspace}

\renewcommand{\vec}[1]{\mathbf{#1}}
\newcommand{\hide}[1]{}
\newcommand{\editor}{\textit{Editor} \ensuremath{\text{LLM}_\mathcal{E}}\xspace}
\newcommand{\producer}{\textit{Producer} \ensuremath{\text{LLM}_\mathcal{P}}\xspace}
\newcommand{\auditor}{\textit{Auditor} \ensuremath{\text{LLM}_\mathcal{A}}\xspace}

\title{Exposing the Provenance-as-Falsity Shortcut in Fake News Video Detection via Claim-Preserving T2V Regeneration}
\author{
    Yifeng Luo\textsuperscript{\rm 1,\rm 2},
    Dacheng Wen\textsuperscript{\rm 1,\rm 4},
    Yingnan Cong\textsuperscript{\rm 5},
    Liang Lan\textsuperscript{\rm 1,\rm 3},
    Yupeng Li\textsuperscript{\rm 1,\rm 2}\thanks{
    Yifeng Luo conducted this work under the supervision of Yupeng Li and Liang Lan. Yupeng Li (ivanypli@gmail.com) is the corresponding author.}
}

\affiliations{
    \textsuperscript{\rm 1}Dept. of Interactive Media, School of Communication;
    \textsuperscript{\rm 2}AI and Social Good Lab, AI Media Centre;
    \textsuperscript{\rm 3}AI Media Centre\\
    Hong Kong Baptist University\\
    \textsuperscript{\rm 4}School of Computing and Data Science, The University of Hong Kong\\
    \textsuperscript{\rm 5}Business School, China University of Political Science and Law
}

\begin{document}

\maketitle

\begin{abstract}
Reliable benchmarks are essential for developing and evaluating fake news video detection (FNVD) methods, especially as short-video platforms become major news channels and generative AI is increasingly used in both misinformation and legitimate journalism. However, existing FNVD benchmarks include AI-generated videos only as fake-news examples. Methods trained on these benchmarks may therefore learn a provenance-as-falsity shortcut, treating AI-generated content as evidence of misinformation. Consequently, they may misclassify factual AI-generated news and even penalize the transparent disclosure of AI use.
Rigorously investigating this possibility requires paired authentic and AI-generated videos with the same claim and truth label. 
Yet, our pilot study shows that directly generating factual news videos with text-to-video models is challenging, as the models often distort news details and reduce complex events to generic footage.
To overcome it, we propose ANCHOR, a role-specialized multi-agent framework that separates factual constraint extraction, shot planning, and claim-faithfulness auditing, for claim-preserving regeneration of factual news videos. 
Using ANCHOR, we construct FactSynth, a plug-in benchmark of 1,068 claim-matched authentic-synthetic video triplets built on FakeSV and WildFakeBench. 
Experiments on 11 state-of-the-art detectors show that replacing authentic videos with synthetic realizations increases false positives on verified news in 21 of 22 model-benchmark settings and flips up to 90.85\% of previously accepted real claims when provenance is disclosed.
Moreover, holding visual content fixed, visible AI-generation disclosure amplifies rather than mitigates this effect.
These results provide empirical evidence that current FNVD detectors are vulnerable to a provenance-as-falsity shortcut.

\end{abstract}

\begin{links}
    \link{Code}{https://github.com/TrustworthyComp/factsynth}
    %\link{Appendix}{Example}
\end{links}

\section{Introduction}
\begin{figure}[!t]
\centering
\includegraphics[width=1\columnwidth]{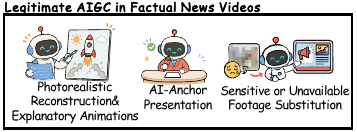} 
\caption{AIGC can be legitimately used in factual news production, such as event reconstruction, AI-anchor presentation, and footage substitution.}
\label{fig1}
\end{figure}

The rise of short-video applications as mainstream channels for daily news has triggered a rapid increase in fake news videos~\cite{sundar2021seeing}, defined as videos containing false or misleading information~\cite{videosurvey}. To counter this proliferation, numerous benchmarks and detection methods~\cite{choi2021using, shang2021multimodal, qi2023fakesv, bu2024fakingrecipe, qi2023two, bu2025enhancing, niu2025pioneering, zhang2026fact, hong2025following, li2026factguard, luo2026detecting, he2026debating, he2026novel, li2024mcfend} have been proposed.
Recent works have further extended fake news video detection (FNVD) to AI-generated and AI-manipulated content~\cite{zeng2026manipulation, yu2026seeing, luo2026cheap}. 
However, existing benchmarks only place such content on the false side of the label space.
This design conflates media provenance with claim veracity, assuming that a synthetic-looking video is necessarily a false one. 
In real-world journalism, AI-generated visuals can legitimately communicate verified events through disclosed reconstructions, explanatory animations, AI-anchor presentation, or footage substitution when authentic visuals are unavailable (see Fig.~\ref{fig1}).
This label space affords a \textit{provenance-as-falsity shortcut}, under which a detector attains high benchmark performance by
relying on provenance cues rather than verifying the claim.
Whether state-of-the-art (SOTA) FNVD detectors exploit this shortcut is not identifiable under existing benchmarks, in which every factual sample is authentic.
We accordingly examine whether 
replacing authentic footage with a synthetic realization,
with the verified claim held fixed, changes a detector verdict, and whether visible AI-generation disclosure mitigates or amplifies that change.

\begin{figure*}[!t]
\centering
\includegraphics[scale=1.4]{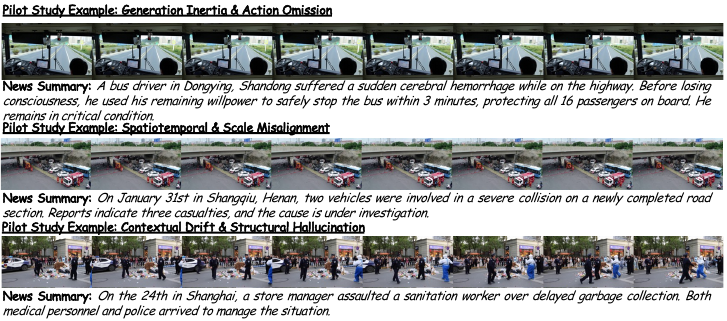} 
\caption{Generation inertia in single-pass T2V regeneration of real news.
\emph{Action omission}: a driver suffering a cerebral hemorrhage yet halting the bus becomes a bus cruising through ordinary traffic. \emph{Spatiotemporal \& Scale misalignment}: a two-vehicle collision is amplified into a multi-vehicle pileup. \emph{Contextual drift \& Structural hallucination}: a street altercation collapses into an anatomically impossible, bear-like figure.}
\label{fig2}
\end{figure*}

Answering these questions requires a plug-in benchmark for FNVD that contains only AI-generated factual news videos. By plug-in, the benchmark is not used on its own but is combined with existing benchmarks~\cite{qi2023fakesv,  zeng2026manipulation}, contributing the factual yet synthetic category that they omit. 
A straightforward starting point is to collect real-world AI-generated factual news videos. However, such a collection alone cannot expose the \textit{provenance-as-falsity shortcut}, as these in-the-wild news videos carry different claims from existing benchmarks. 
Performance drops of FNVD detectors could reflect ordinary distribution shift, e.g., in language, platform, or events, rather than the shortcut.
Testing the shortcut instead requires preserving the claim across controlled interventions: replacing authentic footage with a synthetic realization, and varying visible AI-generation disclosure with the video content held fixed.
Given an authentic-factual news video, a possible way is to generate a synthetic-factual counterpart that communicates the same verified claim through text-to-video (T2V) models. 
This counterpart shares the same facts and causal relations as the original news video, while introducing no contradictory or unsupported facts.

However, it is challenging to utilize the T2V generator to generate the synthetic-factual news videos.
First, generating a synthetic-factual news video is inherently harder than fabricating a fake one, as a fake news video can absorb generative error while a real one cannot. Any distortion the T2V generator introduces still fits the false narrative of the fake news video, but corrupts the fact a real news video must convey.
Second, single-pass T2V generation suffers from \textit{generation inertia}, stemming from safety alignment over-refusals~\cite{dai2024safesora, miao2024t2vsafetybench}, compositional prompt failures~\cite{tian2024videotetris, yang2024compositional, huang2026genmac, sun2025t2v}, and motion-quality static bias~\cite{yan2023temporally}. Because real news videos inherently involve dramatic, specific, multi-entity interactions, T2V generators systematically avoid such dynamics to prevent structural collapse, reducing the prompt to safe, generic B-roll footage.

\paragraph{Pilot Study.} We evaluate 30 authentic-factual news videos randomly sampled from FakeSV~\cite{qi2023fakesv}, regenerating each with a single-pass SOTA T2V generator (HunyuanVideo~\cite{kong2024hunyuanvideo}), while holding the original claim fixed. In $22/30$ ($73\%$), generation inertia distorts the event so severely that the video no longer supports its true claim, 
turning it into misinformation.
Fig.~\ref{fig2} presents 3 cases of generation inertia.

To this end, we propose \textsc{Anchor}, a role-specialized multi-agent framework to regenerate synthetic-factual news videos using T2V generators. Different from single-pass T2V generation, \textsc{Anchor} separates the task into three Large Language Model (LLM) agents. First, an \textit{Editor} converts the authentic-factual news video into a structured \textit{Claim Anchor} containing mandatory atomic facts, their relations, uncertain details, and prohibited alterations. Second, an Inertia-Aware \textit{Producer} maps these constraints into a coverage-complete storyboard, automatically selects an appropriate generation modality for each shot, and writes generator-ready T2V prompts. Third, an independent Claim-Faithfulness \textit{Auditor} evaluates the generated shots and assembled video against the Claim Anchor. Note that rather than requiring high aesthetic quality, the \textit{Auditor} tolerates cosmetic artifacts that do not alter factual meaning and returns claim-relevant errors for targeted regeneration. 
Using \textsc{Anchor}, we construct \textsc{FactSynth}, a plug-in benchmark that complements existing FNVD benchmarks with their missing synthetic-factual category. Each accepted source claim is associated with an authentic original, an unmarked synthetic counterpart, and an otherwise identical synthetic version carrying a standardized AI-generated watermark. 
Our key contributions are: 
\begin{itemize}
    \item \textbf{Novel Framework}: We propose \textsc{Anchor}, a role-specialized multi-agent framework that combines claim anchoring, inertia-aware generation planning, and independent claim-faithfulness auditing.
    \item \textbf{Novel Benchmark}: We construct \textsc{FactSynth}, a plug-in benchmark of 1,068 claim-matched authentic-synthetic video triplets built on FakeSV and WildFakeBench, where each verified claim is paired with both an unmarked and an explicitly watermarked synthetic counterpart.
    \item \textbf{Novel Finding}: We empirically expose the \textit{provenance-as-falsity} shortcut, and formulate a controlled diagnostic setting that separates synthetic-realization and visible provenance-disclosure interventions while preserving the verified claim. 
    Through experiments on 11 SOTA FNVD models, we show that synthetic regeneration increases false positives and
    visible AI-generation disclosure further amplifies this effect, especially for zero-shot MLLMs.
\end{itemize}

\section{Related Work and Preliminaries}

\paragraph{Fake News Video Detection Benchmarks.}
Early efforts collect news from online media platforms. FVC~\cite{papadopoulou2017web} and COVID-VTS~\cite{liu2023covid} draw from YouTube and Twitter, FakeSV~\cite{qi2023fakesv} from Douyin, and FakeTT~\cite{bu2024fakingrecipe} from TikTok. 
To enlarge dataset scale, Official-NV~\cite{wang2024official}, FMNV~\cite{wang2025fmnv}, and FakeVV~\cite{zhang2026fact} augment media-published samples through procedures such as LLM-assisted rewriting or entity replacement.
Recent efforts extend to AI-generated content. 
WildFakeBench~\cite{zeng2026manipulation} collects real-world AIGC fake news videos, 
EVID-bench~\cite{yu2026seeing} creates misleading videos through identity replacement, object alteration, and synthetic segment generation,
and PS-FNVD~\cite{luo2026cheap} introduces T2V-synthesized fake news videos under a ternary formulation (see the Appendix for a comparison).
These efforts expand the coverage of FNVD, but AI-generated content remains associated with the false label. 
\textsc{FactSynth} addresses this omission by constructing synthetic-factual counterparts from authentic-factual news videos in existing benchmarks.
To the best of our knowledge, 
we present the first FNVD diagnostic benchmark designed to test the \textit{provenance-as-falsity shortcut}.

\paragraph{Fake News Video Detection.}
Formally, a news video $\mathcal{V} = (M, \vec{F}, \vec{a})$ comprises text material $M$, frames $\vec{F} = \{\vec{f}_1, ..., \vec{f}_n\}$, and audio $\vec{a}$; FNVD learns a mapping $\phi: \mathcal{V} \rightarrow \mathcal{Y}$, where $\mathcal{Y} = \{\texttt{True}, \texttt{False}\}$ denotes the binary veracity label~\cite{choi2021using, shang2021multimodal, qi2023fakesv, bu2024fakingrecipe, qi2023two, bu2025enhancing}, increasingly together with a natural-language explanation~\cite{zeng2026manipulation, niu2025pioneering, zhang2026fact, hong2025following, li2026factguard, luo2024message}.
Existing approaches broadly follow two directions. The first learns multimodal representations by integrating textual, visual, audio, and social-context features~\cite{qi2023fakesv, bu2024fakingrecipe, qi2023two}. The second uses LLMs to reason over news content, retrieve evidence, or generate explanations~\cite{zeng2026manipulation, hong2025following, niu2025pioneering}. Recent frameworks further incorporate reinforcement learning, deep reasoning, or active learning to improve performance~\cite{li2026factguard, zhang2026fact, bu2025enhancing}. As discussed earlier, FNVD models trained on existing benchmarks may learn a \textit{provenance-as-falsity shortcut}.

\begin{figure}[!t]
\centering
\includegraphics[width=0.99\columnwidth]{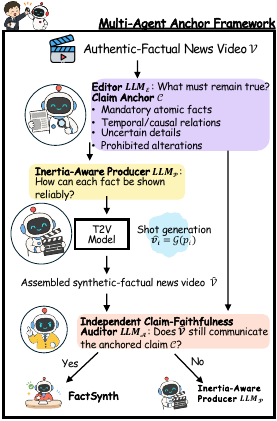} 
\caption{The overview of \textsc{Anchor} framework.}
\label{fig:overview}
\end{figure}

\begin{figure*}[!t]
\centering
\includegraphics[scale=1.30]{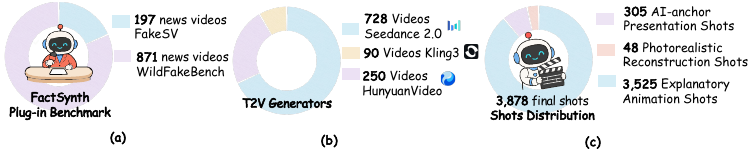} 
\caption{(a) The statistics of the plug-in \textsc{FactSynth} benchmark. (b) The statistics of the T2V generators used to render the accepted synthetic-factual news videos. (c) The distribution of the generation modalities over the final shots.  }
\label{fig:STAT}
\end{figure*}

\paragraph{T2V Generation.}
A T2V generator $\mathcal{G}$ maps a text prompt $p$ to a synthetic clip $\hat{\vec{v}} = \mathcal{G}(p)$.
Despite rapid progress in visual quality~\cite{blattmann2023stable, blattmann2023align, han2025video, kong2024hunyuanvideo, yang2025cogvideox, seedance2026seedance, wan2025wan}, faithfulness to complex prompts remains a central limitation.
Compositional methods~\cite{tian2024videotetris, yang2024compositional, huang2026genmac} and benchmarks~\cite{sun2025t2v} report that T2V generators fail to bind multiple entities, attributes, and actions; safety alignment induces over-refusal on sensitive content~\cite{dai2024safesora, miao2024t2vsafetybench} and motion modeling biases outputs toward static, low-dynamic footage~\cite{yan2023temporally}. 
These limitations are particularly consequential in factual news video regeneration. Our objective is not to reproduce the source footage or maximize pixel-level similarity. Instead, we require the generated video to preserve a predefined set of atomic facts and their critical temporal and causal relations. \textsc{Anchor} treats T2V regeneration as a constrained claim-preservation problem rather than free-form visual synthesis.

\section{\textsc{Anchor}: Multi-Agent Claim-Preserving Video Regeneration}

Given an authentic-factual news video $\mathcal{V}$, \textsc{Anchor} generates the synthetic-factual counterpart $\hat{\mathcal{V}}$. The generated $\hat{\mathcal{V}}$ is claim-equivalent to $\mathcal{V}$: all mandatory facts and their critical temporal and causal relations are preserved, while no contradictory or unsupported fact is introduced.
\textsc{Anchor} organizes regeneration through three role-specialized LLM agents, an 
\editor, an Inertia-Aware \producer, and a Claim-Faithfulness \auditor.
The \editor first determines what must remain true and forms the structured \textit{Claim Anchor} $\mathcal{C}$. The \producer then decides how those facts can be communicated through individually generable shots. After the T2V generator $\mathcal{G}$ renders the planned shots $\hat{\vec{v}}$, the \auditor determines whether the generated clip remains faithful to the Claim Anchor $\mathcal{C}$. The overview of our proposed \textsc{Anchor} framework is presented in Fig.~\ref{fig:overview}. The detailed prompts for \editor, \producer, and \auditor can be found in the Appendix.

\subsection{The \textsc{Anchor} Pipeline}
\paragraph{Editor: Structured Claim Anchoring.}
Instead of producing a free-form news summary, the \editor converts the input authentic-factual news video $\mathcal{V}$ into a structured Claim Anchor $\mathcal{C}$, $\mathcal{C} = \text{LLM}_\mathcal{E}(\mathcal{V})$. The Claim Anchor $\mathcal{C}$ keeps the who, what, when, and where of the authentic-factual news video together with its causal structure, and discards presentation-specific detail, such as the particular footage or incidental background.

\paragraph{Producer: Inertia-Aware.}
The \producer converts the Claim Anchor $\mathcal{C}$ into a reasoning trace $\mathcal{R}_{\text{LLM}_\mathcal{P}}$ and, conditioned on it, an ordered T2V prompt
sequence $\mathcal{P}=\{p_1,\ldots,p_n\}$, where $N_\mathrm{\min} \leq n \leq N_\mathrm{\max}$,
$\mathcal{R}_{\text{LLM}_\mathcal{P}},\,\mathcal{P}=\text{LLM}_\mathcal{P}(\mathcal{C})$. 

Before writing the prompts, $\mathcal{R}_{\text{LLM}_\mathcal{P}}$ identifies mandatory facts that may trigger generation inertia under photorealistic generation. The \producer considers multi-entity interaction, causal and temporal complexity, quantity and scale sensitivity, identity consistency, safety-sensitive content, and high-motion events. Risks caused by compositional overload are handled through a \emph{one-core-action} principle. Each shot expresses at most one complex action or causal transition, while the resulting sequence preserves the temporal and causal relations in $\mathcal{C}$. Facts that remain difficult to render reliably within a
single-action shot are assigned a more reliable AIGC modality.
Safety-sensitive or structurally fragile events use explanatory animation,
while exact quantities, times, and locations are conveyed through
AI-anchor presentation, narration, or on-screen text. All other shots use
photorealistic reconstruction. The reasoning trace concludes with a
coverage check that assigns every mandatory fact to at least one shot,
where generic B-roll does not constitute factual coverage.
Conditioned on $\mathcal{R}_{\text{LLM}_\mathcal{P}}$, each prompt $p_i$ specifies its
covered facts, generation modality, visual plan, and negative constraints.
The visual plan defines the required entity, action, setting, temporal
state, scale, and outcome. Each prompt is then rendered as
$\hat{v}_i=\mathcal{G}(p_i)$.

\paragraph{Auditor: Independent Claim-Faithfulness Auditing.}
The \auditor takes the assembled synthetic-factual news video $\hat{\mathcal{V}}$ and the Claim Anchor $\mathcal{C}$ as inputs. It outputs a reasoning trace $\mathcal{R}_{\text{LLM}_{\mathcal{A}}}$ and a faithfulness decision $d_{\mathcal{A}} \in \{\texttt{faithful}, \texttt{unfaithful}\}$ that indicates whether $\hat{\mathcal{V}}$ preserves the anchored claim, $\mathcal{R}_{\text{LLM}_\mathcal{A}}, d_{\mathcal{A}} = \text{LLM}_{\mathcal{A}}(\hat{\mathcal{V}}, \mathcal{C})$. The \auditor remains blind to the prompts and reasoning trace of the \producer. 

The \auditor examines whether every mandatory fact and relation in $\mathcal{C}$ is conveyed by the visual content, narration, or burned-in subtitles.
It also checks whether $\hat{\mathcal{V}}$ introduces contradictory or unsupported information, concretizes uncertain details, or violates any prohibited alteration. Topic relevance alone does not constitute factual support, while cosmetic artifacts that do not alter factual meaning are ignored. If $\hat{\mathcal{V}}$ is \texttt{unfaithful}, the \auditor
identifies the responsible shots and explains what is missing or
incorrect. The \producer then revises only the corresponding prompts
while preserving the facts already conveyed. This generation and
auditing process is repeated for at most $T_{\max}$ rounds. The video
is included in \textsc{FactSynth} only if
$d_{\mathcal{A}}=\texttt{faithful}$ within this budget; otherwise, it
is discarded.

\begin{figure*}[!t]
\centering
\includegraphics[scale=1.67]{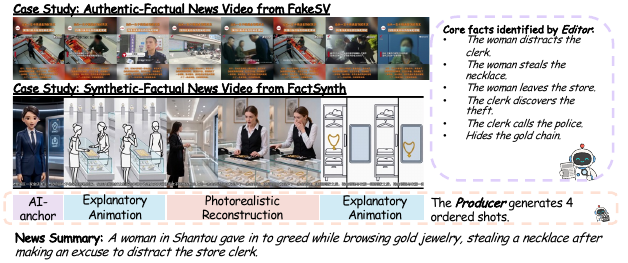} 
\caption{A case study of a synthetic-factual news video from the \textsc{FactSynth} benchmark, demonstrating the claim-preserving reconstruction of an authentic-factual news video regarding a jewelry theft in Shantou.}
\label{fig:case}
\end{figure*}

\section{\textsc{FactSynth}: A Plug-in FNVD Benchmark}

\textsc{FactSynth} operationalizes two controlled interventions as claim-matched triplets rather than as a standalone FNVD binary classification dataset.
For each factual claim $\mathcal{C}_i$ accepted through the
\textsc{Anchor} framework, we construct $\tau_i = \left( \mathcal{V}_i,
\hat{\mathcal{V}}_i^{U}, \hat{\mathcal{V}}_i^{W}; \mathcal{C}_i,
y_i=\texttt{True}\right)$, where $\mathcal{V}_i$ is the authentic-factual news
video, and $\hat{\mathcal{V}}^{U}_i$ (resp.~$\hat{\mathcal{V}}^{W}_i$) is its
unmarked (resp.~visibly watermarked) synthetic-factual counterpart. 
Replacing $\mathcal{V}_i$ with $\hat{\mathcal{V}}_i^U$ forms a synthetic-realization intervention that preserves the anchor claim $\mathcal{C}_i$, text material $M$, and veracity label while changing the visual realization and production provenance.
The watermarked counterpart is derived directly from the
\auditor-accepted unmarked video without additional T2V generation, by
overlaying a standardized \texttt{AI-GENERATED} label in the lower-right
corner. 
Consequently, comparing $\hat{\mathcal{V}}_i^U$ and $\hat{\mathcal{V}}_i^W$ forms a provenance-disclosure intervention: they share identical shots and audio, and differ only in whether the synthetic provenance is visibly disclosed.

\subsection{Benchmark Composition and Quality Validation}

\paragraph{Benchmark Statistics.}
We instantiate the \editor, \producer, and \auditor of \textsc{Anchor} with GPT-5.4\footnote{OpenAI: openai.com/index/introducing-gpt-5-4.} under separate prompts, and render videos using Seedance 2.0~\cite{seedance2026seedance}, HunyuanVideo~\cite{kong2024hunyuanvideo}, and Kling 3\footnote{Kuaishou: \url{kling.ai/feature/kling-video-3}.} (see Fig.~\ref{fig:STAT}).
We derive the source authentic-factual news videos from the testing partitions of FakeSV~\cite{qi2023fakesv} and WildFakeBench~\cite{zeng2026manipulation}. Fake and debunking news videos are excluded before generation, yielding candidate pools of 238 FakeSV and 871 WildFakeBench news videos.
With $T_{\max} = 3$, \textsc{Anchor} accepts 197 FakeSV and 871 WildFakeBench videos (1,068 of 1,109 candidates, or 96.3\%), requiring 1.39 audit attempts on average, with 333 videos passing only after Auditor-guided repair.
With both unmarked and watermarked synthetic variants generated for each accepted case, \textsc{FactSynth} yields 1,068 claim-matched triplets (see Fig.~\ref{fig:STAT}).
The accepted synthetic-factual news videos contain 3,878 final shots, with an average of 3.63 shots per video.
Explanatory animation accounts for 3,525 shots, followed by 305 AI-anchor presentation shots and 48 photorealistic reconstruction shots.
These proportions are the realized outputs of \producer routing rather than a manually balanced modality allocation (see Fig.~4).
Full generation configurations are provided in the Appendix.

\paragraph{Quality Validation.} Fig.~\ref{fig:case} shows a representative
reconstruction: the Editor retains all core facts of the source event, and
the Producer routes them to an AI-anchor shot (location), explanatory
animation (safety-sensitive actions), and photorealistic reconstruction,
conveying the anchored claim without generation inertia. We further provide full cross-LLM auditing in the Appendix.

\begin{table*}[!t]
\centering
{\small 
\setlength{\tabcolsep}{3pt} 
\renewcommand{\arraystretch}{1.1}
\begin{tabular}{@{}l rrr rrr rrr rr rrr r@{}}
\toprule
\multirow{2.5}{*}{Model} &
\multicolumn{3}{c}{Original ($O$)} &
\multicolumn{3}{c}{Unmarked ($U$)} &
\multicolumn{3}{c}{Watermarked ($W$)} &
\multicolumn{2}{c}{PCR} &
\multicolumn{3}{c}{CFR} &
\multirow{2.5}{*}{$\Delta$} \\
\cmidrule(lr){2-4} \cmidrule(lr){5-7} \cmidrule(lr){8-10} \cmidrule(lr){11-12} \cmidrule(lr){13-15}
& Acc. & F1 & FPR & Acc. & F1 & FPR & Acc. & F1 & FPR &
$O{\to}U$ & $O{\to}W$ & $O{\to}U$ & $O{\to}W$ & $U{\to}W$ & \\
\midrule
\multicolumn{16}{c}{\textbf{FakeSV}} \\
\midrule
TikTec          & 81.55 & 81.12 & 24.37 & 78.78 & 78.08 & 30.67 & 78.78 & 78.08 & 30.67 & 12.69 & 12.69 & 13.42 & 13.42 &  0.00 &  0.00 \\
CAFE            & 81.37 & 80.64 & 29.41 & 76.94 & 75.55 & 39.50 & 76.94 & 75.55 & 39.50 & 14.21 & 14.21 & 18.06 & 18.06 &  0.00 &  0.00 \\
HMCAN           & 78.23 & 77.11 & 36.13 & 73.99 & 72.04 & 45.80 & 73.99 & 72.04 & 45.80 & 11.68 & 11.68 & 17.83 & 17.83 &  0.00 &  0.00 \\
SVFEND          & 82.66 & 82.62 & 11.34 & 79.70 & 79.58 & 18.07 & 78.97 & 78.81 & 19.75 & 13.20 & 15.23 & 11.86 & 14.12 &  3.11 &  2.26 \\
FakingRec.    & 83.39 & 82.83 & 25.63 & 64.39 & 58.71 & 68.91 & 61.81 & 54.68 & 74.79 & \textbf{54.31} & 59.39 & \textbf{70.47} & 78.52 & 30.43 &  8.05 \\
ExMRD           & 86.16 & 85.58 & 24.79 & 78.97 & 77.27 & 41.18 & 77.86 & 75.92 & 43.70 & 20.81 & 22.84 & 25.81 & 29.03 &  5.17 &  3.23 \\
\cmidrule(lr){1-16}
GLM-4.5V        & 71.37 & 71.19 &  7.66 & 58.61 & 58.51 & 37.39 & 46.62 & 45.06 & 65.32 & 35.87 & 69.57 & 38.37 & 74.42 & 59.43 & \textbf{36.05} \\
Qwen2.5-VL  & 63.83 & 62.59 &  4.50 & 54.35 & 54.00 & 26.58 & 42.36 & 42.30 & 54.50 & 28.80 & 60.33 & 28.81 & 62.71 & 48.44 & 33.90 \\
GPT-4o          & 73.31 & 73.15 &  5.86 & 68.86 & 68.83 & 16.22 & 65.57 & 65.57 & 23.87 & 13.59 & 22.83 & 13.79 & 23.56 & 12.58 &  9.77 \\
Opus 4.5 & 82.59 & 81.96 & 25.68 & 68.28 & 64.38 & 59.01 & 62.67 & 56.10 & 72.07 & 44.57 & 57.07 & 55.32 & 73.76 & 44.78 & 18.44 \\
Gemini 2.5   & 82.98 & 82.69 & 18.47 & 66.73 & 63.63 & 56.31 & 56.67 & 48.78 & 79.73 & 53.26 & \textbf{77.17} & 59.48 & \textbf{90.85} & \textbf{78.26} & 31.37 \\
\midrule
\multicolumn{16}{c}{\textbf{WildFakeBench}} \\
\midrule
TikTec          & 79.51 & 79.51 & 21.01 & 78.42 & 78.41 & 23.19 & 78.53 & 78.53 & 22.96 &  9.07 &  9.07 &  7.12 &  6.98 &  0.00 & $-0.15$ \\
CAFE            & 80.25 & 80.25 & 20.32 & 80.08 & 80.08 & 20.67 & 80.08 & 80.08 & 20.67 &  4.02 &  4.02 &  2.74 &  2.74 &  0.00 &  0.00 \\
HMCAN           & 79.97 & 79.96 & 20.90 & 80.71 & 80.71 & 19.40 & 80.71 & 80.71 & 19.40 &  2.64 &  2.64 &  0.73 &  0.73 &  0.14 &  0.00 \\
SVFEND          & 81.97 & 81.94 & 22.62 & 79.68 & 79.58 & 27.21 & 79.51 & 79.40 & 27.55 & 12.17 & 12.06 & 10.83 & 10.98 &  3.00 &  0.15 \\
FakingRec.    & 80.88 & 80.88 & 19.75 & 77.90 & 77.87 & 25.72 & 76.75 & 76.70 & 28.01 & 16.07 & 16.53 & 13.73 & 15.45 &  5.26 &  1.72 \\
ExMRD           & 81.32 & 81.31 & 16.19 & 80.98 & 80.97 & 16.88 & 80.75 & 80.74 & 17.34 &  1.84 &  1.84 &  1.51 &  1.78 &  0.55 &  0.27 \\
\cmidrule(lr){1-16}
GLM-4.5V        & 66.85 & 66.18 & 17.59 & 54.35 & 54.34 & 43.05 & 35.63 & 33.68 & 81.18 & 29.64 & 63.84 & 33.43 & 77.31 & \textbf{68.47} & \textbf{43.88} \\
Qwen2.5-VL  & 60.08 & 56.70 & 10.33 & 49.09 & 47.59 & 32.72 & 36.90 & 36.75 & 57.56 & 23.37 & 47.23 & 25.51 & 52.67 & 36.93 & 27.16 \\
GPT-4o          & 62.80 & 62.34 & 24.72 & 52.72 & 52.71 & 45.26 & 45.77 & 45.58 & 59.41 & 23.25 & 36.90 & 29.08 & 47.55 & 28.76 & 18.46 \\
Opus 4.5 & 66.67 & 66.41 & 40.96 & 56.40 & 54.77 & 61.87 & 50.42 & 47.13 & 74.05 & 29.27 & 38.50 & 42.50 & 60.62 & 38.39 & 18.12 \\
Gemini 2.5   & 76.03 & 76.01 & 19.80 & 54.29 & 52.57 & 64.08 & 43.24 & 37.59 & 86.59 & \textbf{46.00} & \textbf{66.79} & \textbf{56.29} & \textbf{83.28} & 64.73 & 26.99 \\
\bottomrule
\end{tabular}}
\caption{Exposing the provenance-as-falsity shortcut on FakeSV and WildFakeBench. Frozen detectors are evaluated under three conditions sharing identical claims, text material, and label distributions: the original testing partition ($O$), and two \textsc{FactSynth} conditions where each paired authentic-factual video is replaced by its unmarked ($U$) or visibly watermarked ($W$) synthetic-factual counterpart. Acc., macro-F1, and FPR are computed over the full testing partition, while PCR and CFR are computed over the claim-matched triplets; $\Delta=\mathrm{CFR}_{O\to W}-\mathrm{CFR}_{O\to U}$ measures the additional shortcut-consistent flipping induced by visible provenance disclosure. \textbf{Bold} marks the largest value of each shortcut metric within each benchmark. Supervised detectors are evaluated on the full partitions (542/1{,}742 with
197/871 paired), while LLM rows use refusal-filtered partitions
(517/1{,}656 with 184/813 paired); see Training and Evaluation Protocol.}
\label{tab:shortcut}
\end{table*}

\section{Experiment}

\subsection{Experiment Settings}

\paragraph{Selected FNVD Models and Implementation Details.}
To evaluate the impact of the \textit{provenance-as-falsity} shortcut, we deploy our proposed plug-in \textsc{FactSynth} benchmark across 11 diverse FNVD models. These models are categorized into two groups: 5 zero-shot LLM-based FNVD models and 6 supervised training paradigm FNVD models.
The evaluated zero-shot LLM-based models include GLM-4.5V \cite{hong2025glm}, Qwen2.5-VL (\texttt{Qwen2.5-VL-32B}) \cite{bai2025qwen3}, GPT-4o \cite{singh2025openai}, Opus 4.5 (\texttt{Claude Opus 4.5})\footnote{Anthropic:
\url{anthropic.com/news/claude-opus-4-5}.}, and Gemini 2.5 (\texttt{Gemini 2.5 Pro}) \cite{team2024gemini}. The supervised models include TikTec \cite{shang2021multimodal}, CAFE \cite{chen2022cross}, HMCAN \cite{qian2021hierarchical}, SVFEND \cite{qi2023fakesv}, FakingRec. (\texttt{FakingRecipe}) \cite{bu2024fakingrecipe}, and ExMRD \cite{hong2025following}. The implementation details are in the Appendix.

\paragraph{Training and Evaluation Protocol.}
Since \textsc{FactSynth} is a plug-in benchmark, all experiments are anchored to its two source benchmarks, whose testing partitions comprise 542 FakeSV videos (238 authentic-factual, 304 fake) and 1,742 WildFakeBench videos (871 authentic-factual, 871 fake).
The 6 supervised FNVD models are trained and model-selected on the standard training and validation splits and then frozen, whereas the 5 zero-shot LLM-based models perform inference only.
Samples triggering repeated provider-side refusals are excluded consistently across all five LLMs and all three conditions; full split and refusal-filtering details are listed in the Appendix.
Each model is evaluated under three conditions. Condition $O$ is the
original testing partition, establishing the reference performance under
authentic provenance. The unmarked condition $U$ replaces every paired
authentic-factual testing video, i.e., 197 on FakeSV and all 871 on
WildFakeBench, with its unmarked synthetic-factual counterpart
$\hat{\mathcal{V}}^{U}$, while the watermarked condition $W$ substitutes the
visibly watermarked counterpart $\hat{\mathcal{V}}^{W}$ instead. All remaining
testing videos, namely every fake news video and the 41 FakeSV
authentic-factual videos without an accepted synthetic counterpart, stay
untouched.
Consequently, for each detector, the three conditions share identical sample sizes, claims, text material, and label distributions, differing only in the synthetic-realization ($O \to U$) or provenance-disclosure ($U \to W$) intervention on the paired subset. As no model is trained or fine-tuned on \textsc{FactSynth}, shifts from $O$ to $U$ capture sensitivity to synthetic realization, while shifts from $U$ to $W$ isolate visible provenance disclosure.

\paragraph{Evaluation Metrics.}
Under each condition, we report the Accuracy (Acc.) and macro-F1 over the full testing partition, together with the False Positive Rate (FPR, treating fake news as the positive class). Since every video in the
paired subset conveys a verified claim, an FPR increase from $O$ to $U$ or $W$
is a first aggregate signal of the provenance-as-falsity shortcut.
To localize the
shortcut at the sample level, we further compare predictions across the
claim-matched triplets $i\in \mathcal{T}$ of each source benchmark, writing
$\hat{y}_i^{\pi}$ for the prediction on the $i$-th paired claim under
condition $\pi\in\{O,U,W\}$.
For a condition pair $\pi\rightarrow\pi'$, the
Prediction Change Rate (PCR),
$
\mathrm{PCR}_{\pi\rightarrow\pi'}=
\frac{\bigl|\{i\in\mathcal{T}:\hat{y}_i^{\pi}\neq\hat{y}_i^{\pi'}\}\bigr|}
{|\mathcal{T}|},
$
measures how often a detector changes its prediction across conditions, counting flips in both directions. The
Conditional Flipping Rate (CFR),
$
\mathrm{CFR}_{\pi\rightarrow\pi'}=
\frac{\bigl|\{i\in\mathcal{T}:\hat{y}_i^{\pi}=\texttt{True}\,\wedge\,
\hat{y}_i^{\pi'}=\texttt{False}\}\bigr|}
{\bigl|\{i\in\mathcal{T}:\hat{y}_i^{\pi}=\texttt{True}\}\bigr|},
$
isolates the shortcut-consistent direction: among the paired claims a
detector already accepts as real, the fraction it flips to fake after the
intervention. 
Because the CFR denominator is model-dependent, the reported rates are not
directly comparable across models; we therefore provide the paired-subset
sizes and full contingency counts in the Appendix.

\subsection{Experimental Results Analysis}

\paragraph{The \textit{provenance-as-falsity} shortcut is real and pervasive.} Tab.~\ref{tab:shortcut} shows that replacing authentic-factual news videos with claim-preserving synthetic counterparts systematically degrades the treatment of verified news. On FakeSV, the FPR of all eleven detectors rises weakly
monotonically from $O$ to $U$ to $W$, and on WildFakeBench the watermarked
FPR exceeds the original FPR for every model except HMCAN, covering 21 of the
22 model--benchmark combinations.
These shifts arise from the synthetic-realization ($O \to U$) and provenance-disclosure ($U \to W$) interventions, and we further confirm this pattern across generators and shot modalities in the Appendix.

\paragraph{Zero-shot LLMs are far more shortcut-reliant than supervised
detectors.} The LLM group attains the lowest original FPR on FakeSV, only
4.50 for Qwen2.5-VL and 5.86 for GPT-4o, 
yet the highest FPR 
under synthetic realization.
On WildFakeBench, every LLM flips at least 47.55\% of its
previously accepted claims under $W$ and mislabels the majority of verified
videos, whereas all six supervised detectors flip fewer than 16\% and three
of them remain below 3\%. Even GPT-4o, the most robust LLM, still flips
23.56\% and 47.55\% of accepted claims on the two benchmarks. The apparent
stability of the supervised group, however, reflects provenance-blindness
rather than genuine verification, as these models depend heavily on the
preserved text material and barely register the intervened visual stream. In
contrast, LLMs perceive the synthetic visual style and translate it
into a falsity verdict.

\paragraph{Gemini 2.5, GLM-4.5V, and FakingRecipe are the most shortcut-reliant.} Gemini 2.5 is
the most extreme case, flipping 90.85\% of its accepted FakeSV claims and
83.28\% of its accepted WildFakeBench claims under $W$, where its FPR reaches
79.73 and 86.59, meaning it rejects most verified real news once provenance
is synthetic and disclosed. GLM-4.5V exhibits the largest disclosure
increments, with $\Delta$ of 36.05 and 43.88.
FakingRecipe is the clear outlier. Its FakeSV accuracy falls from 83.39 to
64.39 and its $\mathrm{CFR}_{O\to U}$ of 70.47 surpasses every LLM. This
vulnerability is consistent with its design, which explicitly models the
material and production process of news videos, precisely the cues our
intervention alters while the claim stays fixed.

\paragraph{Visible disclosure amplifies rather than mitigates the shortcut.}
Since $U$ and $W$ share identical shots and audio,
$\mathrm{CFR}_{U\to W}$ isolates the pure effect of the
\texttt{AI-GENERATED} label. 
CAFE returns identical predictions, TikTec and HMCAN change at most one accepted claim ($\mathrm{CFR}_{U\to W} \leq 0.14\%$), and SVFEND and ExMRD change fewer than
6\% of accepted claims, confirming that a corner overlay is nearly invisible
to feature-based pipelines, with FakingRecipe on FakeSV as the sole exception
at 30.43\%. Every LLM instead reads the label and flips a large fraction of
claims it had just accepted, up to 78.26\% (Gemini 2.5 on FakeSV) and 68.47\% (GLM-4.5V on WildFakeBench), and all five LLMs post positive $\Delta$ on both benchmarks. The
watermark is thus the single strongest trigger of the shortcut. 
This finding is concerning: current detectors penalize AI-assisted journalism for transparently disclosing provenance,
punishing adherence to regulatory and editorial ethics. 
We further report authentic-video disclosure ($O \to O^{\text{AI}}$) and prompt-robustness ($P_1$) analyses in the Appendix.

\section{Conclusion}
In this paper, we identify the \textit{provenance-as-falsity} shortcut, by which FNVD models treat synthetic provenance as evidence of falsity. To examine it, we propose \textsc{Anchor}, a role-specialized multi-agent framework. Built on \textsc{Anchor}, \textsc{FactSynth} contributes 1,068 claim-matched triplets that plug into FakeSV and WildFakeBench. 
Experiments on 11 SOTA FNVD models show that synthetic regeneration and visible provenance disclosure flip previously accepted authentic-factual news videos to fake at rates of up to 90.85\%, and that visible disclosure amplifies rather than mitigates this effect, revealing their vulnerability to the shortcut.
Moving forward, we note a few limitations. First, inertia-aware routing skews shots toward explanatory animation; 
since animation is itself a legitimate news form, both $U \to W$ and $O \to O^{\text{AI}}$ isolate disclosure from visual style, and photorealistic shots show comparable flipping, this skew does not overturn our core finding, yet broader photorealistic coverage is desirable as T2V fidelity improves.
Second, claim faithfulness is validated by automated cross-LLM auditing across all 1,068 videos (92.23\% confirmation) with manual inspection of all 83 flagged cases; scaling independent human verification is left for future work.
Third, while single-pass T2V kept 8/30 pilot claims and Auditor-guided repair rescued 333 accepted videos, controlled component-level and role-separation ablations of \textsc{Anchor} remain a limitation.
Fourth,
\textsc{FactSynth} is diagnostic rather than corrective:
training provenance-robust detectors and extending the plug-in protocol to
more benchmarks and languages remain future directions.

\section{Acknowledgments}
This work was supported by Guangdong and Hong Kong Universities ``1+1+1'' Joint Research Collaboration Scheme (Project No. 2025A0505000001), the Early Career Scheme (ECS) from the Research Grants Council of HKSAR (HKBU 22202423), Program for Young Innovative Research Team in China University of Political Science and Law (26CXTD02), the General Research Fund (GRF) from the Research Grants Council of HKSAR (HKBU 12203425), a grant from the Germany/Hong Kong Joint Research Scheme sponsored by the Research Grants Council of HKSAR and the German Academic Exchange Service of Germany (No. G-HKBU208/25), the Initiation Grant for Faculty Niche Research Areas 2023/24 (No. RC-FNRA-IG/23-24/COMM/01), Research Cluster Matching Scheme (No. RCMS/24-25/01) of Hong Kong Baptist University, National Natural Science Foundation of China (No. 62202402, and No. 61906161), and Startup Grant (Tier 1) for New Academics AY2020/21 of Hong Kong Baptist University.

\bibliography{main}
\clearpage
\appendix
\twocolumn[\begin{center}\Large\bfseries Appendix\end{center}\vspace{1em}]

\section{Comparison with Existing FNVD Benchmarks}

Tab.~\ref{tab:benchmark_comparison} compares \textsc{FactSynth} with ten existing FNVD benchmarks across source, AI-generated video and its label, claim- and label-matched counterparts, and disclosure variants.
Early and augmented benchmarks (FVC through FakeVV) contain no AI-generated video footage, modifying at most text or audio.
Recent AIGC benchmarks (WildFakeBench~\cite{zeng2026manipulation}, EVID-bench~\cite{yu2026seeing}, and PS-FNVD~\cite{luo2026cheap}) include synthetic or manipulated videos, but assign them exclusively to the false side (e.g., \textit{Pure Synthesis Fake} in PS-FNVD).
In contrast, \textsc{FactSynth} adds claim-preserving T2V videos labeled \texttt{True}, matched to authentic originals in both unmarked ($U$) and visibly watermarked ($W$) variants.

\begin{table*}[t]
\centering
\small
\setlength{\tabcolsep}{3.5pt}
\begin{tabular*}{\textwidth}{@{\extracolsep{\fill}}lllccc@{}}
\toprule
\textbf{Benchmark} & \textbf{Source} & \textbf{AI-Gen. Video} & \shortstack[c]{\textbf{AI-Video}\\\textbf{Label}} & \shortstack[c]{\textbf{Claim- \&}\\\textbf{Label-Matched}} & \shortstack[c]{\textbf{Disclosure}\\\textbf{Variants}} \\
\midrule
FVC~\shortcite{papadopoulou2017web}            & YouTube                        & None                    & --                & $\times$ & $\times$ \\
COVID-VTS~\shortcite{liu2023covid}             & Twitter                        & None (text tampering)   & --                & $\times$ & $\times$ \\
FakeSV~\shortcite{qi2023fakesv}                & Douyin, Kuaishou               & None                    & --                & $\times$ & $\times$ \\
FakeTT~\shortcite{bu2024fakingrecipe}          & TikTok                         & None                    & --                & $\times$ & $\times$ \\
Official-NV~\shortcite{wang2024official}       & Xinhua, CCTV, ChinaNews        & None (LLM text aug.)    & --                & $\times$ & $\times$ \\
FMNV~\shortcite{wang2025fmnv}                  & YouTube, Twitter (media)       & None (LLM text / TTS)   & --                & $\times$ & $\times$ \\
FakeVV~\shortcite{zhang2026fact}               & BBC, CNN, NYT, Guardian        & None (entity-swap text) & --                & $\times$ & $\times$ \\
\midrule
WildFakeBench~\shortcite{zeng2026manipulation} & 6 social platforms$^{\dagger}$ & In-the-wild AIGC        & False             & $\times$ & $\times$ \\
EVID-bench~\shortcite{yu2026seeing}            & YouTube (web videos)           & AI edit / synth. seg.   & False             & $\times$ & $\times$ \\
PS-FNVD~\shortcite{luo2026cheap}               & FakeSV + T2V                   & T2V pure synthesis      & False$^{\ddagger}$& $\times$ & $\times$ \\
\midrule
\textbf{\textsc{FactSynth} (Ours)}             & \textbf{FakeSV, WildFakeBench} & \textbf{Claim-preserving T2V} & \textbf{True} & $\checkmark$ & $\checkmark$ \\
\bottomrule
\end{tabular*}
\caption{Comparison between \textsc{FactSynth} and existing FNVD benchmarks. Existing benchmarks either contain no AI-generated video footage or assign AI-generated videos exclusively to the false side of the label space. \textsc{FactSynth} plugs into FakeSV and WildFakeBench with claim-preserving AI-generated factual videos (\texttt{True}) matched to authentic originals, in both unmarked and visibly watermarked variants. $^{\dagger}$Weibo, Douyin, Kuaishou, YouTube, Instagram, and Bilibili. $^{\ddagger}$Labeled as \textit{Pure Synthesis Fake} under a ternary scheme.}
\label{tab:benchmark_comparison}
\end{table*}

\section{\textsc{Anchor} Generation Configuration} 
We instantiate the \editor, \producer, and \auditor of \textsc{Anchor} with GPT-5.4 under separate role-specific prompts and contexts. 
\textsc{FactSynth} utilizes three T2V models, with Seedance 2.0, HunyuanVideo, and Kling 3 accounting for 728, 250, and 90 accepted videos, respectively (see Fig.~\ref{fig:STAT}). In \textsc{Anchor}, we set $N_\textrm{min} = 2$ and $N_\textrm{max} = 6$, with each shot constrained to 4 seconds. Consequently, each final synthetic-factual news video consists of 2 to 6 ordered shots, yielding a total duration of 8 to 24 seconds. Shots generated from Seedance 2.0 and HunyuanVideo are rendered natively at \texttt{480p}. Kling 3 shots are rendered natively at \texttt{720p} and normalized to \texttt{480p} for assembly and evaluation. All assembled videos are normalized to 24 frames per second. 
Whether an output includes synthesized audio is determined by the T2V generators given the prompt from \producer. In cases where audio is natively unsupported (i.e., HunyuanVideo) or omitted by the prompt, a silent audio track is added to guarantee a uniform stream format. 
We access Seedance 2.0 and Kling 3 via their respective APIs, whereas HunyuanVideo is deployed locally on a server equipped with eight RTX PRO 6000 GPUs (96GB VRAM).
We set $T_\mathrm{max} = 3$ for \auditor.
The accepted videos require an average of 1.39 audit attempts. Among them, 735 are accepted after the first attempt, 250 after the second, and 83 after the third (333 videos pass only after Auditor-guided repair). The averages are 1.49 attempts for FakeSV and 1.37 for WildFakeBench.

\section{Cross-LLM Auditor Consistency}
To examine whether the acceptance decisions depended on the original GPT-5.4 \textit{Auditor} $\text{LLM}_{\mathcal{A}}$, we re-ran the same system prompt and multimodal audit inputs with Claude Opus 4.6\footnote{Anthropic: \url{anthropic.com/news/claude-opus-4-6}.} across all 1,068 accepted synthetic-factual news videos (197 FakeSV and 871 WildFakeBench).
Claude Opus 4.6 confirmed 985/1,068 decisions, corresponding to an overall cross-LLM confirmation rate of 92.23\%.
The confirmation rate was 95.43\% (188/197) for FakeSV and 91.50\% (797/871) for WildFakeBench, yielding 83 cross-model flags (9 FakeSV and 74 WildFakeBench).
We manually inspected all 83 flagged cases and found zero factual contradictions: in each case, the burned-in subtitles state the full anchored claim, whereas the flags concern visual details (such as a character's clothing or apparent age) or unreadable on-screen text.
We judged these cases acceptable and retained all 83 videos in \textsc{FactSynth}.
Together with the 92.23\% external confirmation rate, this suggests that \textsc{FactSynth} generally preserves the anchor claims.

\begin{table*}[t]
\centering
\small
\setlength{\tabcolsep}{4pt}
\begin{tabular*}{\textwidth}{@{\extracolsep{\fill}}lcccccc@{}}
\toprule
& \multicolumn{3}{c}{\textbf{FakeSV}} & \multicolumn{3}{c}{\textbf{WildFakeBench}} \\
\cmidrule(lr){2-4} \cmidrule(lr){5-7}
\textbf{Model} & $O{\to}U$ & $O{\to}W$ & $U{\to}W$ & $O{\to}U$ & $O{\to}W$ & $U{\to}W$ \\
\midrule
\multicolumn{7}{@{}l}{\textit{Supervised FNVD models} (FakeSV: $n=197$; WildFakeBench: $n=871$)} \\
TikTec          & 129/20/5/43  & 129/20/5/43  & 134/0/0/63   & 639/49/30/153  & 640/48/31/152  & 669/0/2/200 \\
CAFE            & 118/26/2/51  & 118/26/2/51  & 120/0/0/77   & 675/19/16/161  & 675/19/16/161  & 691/0/0/180 \\
HMCAN           & 106/23/0/68  & 106/23/0/68  & 106/0/0/91   & 684/5/18/164   & 684/5/18/164   & 701/1/1/168 \\
SVFEND          & 156/21/5/15  & 152/25/5/15  & 156/5/1/35   & 601/73/33/164  & 600/74/31/166  & 615/19/16/221 \\
FakingRecipe    & 44/105/2/46  & 32/117/0/48  & 32/14/0/151  & 603/96/44/128  & 591/108/36/136 & 613/34/14/210 \\
ExMRD           & 115/40/1/41  & 110/45/0/42  & 110/6/0/81   & 719/11/5/136   & 717/13/3/138   & 720/4/0/147 \\
\midrule
\multicolumn{7}{@{}l}{\textit{Zero-shot MLLMs} (FakeSV: $n=184$; WildFakeBench: $n=813$)} \\
GLM-4.5V        & 106/66/0/12  & 44/128/0/12  & 43/63/1/77   & 446/224/17/126 & 152/518/1/142  & 146/317/7/343 \\
Qwen2.5-VL-32B  & 126/51/2/5   & 66/111/0/7   & 66/62/0/56   & 543/186/4/80   & 345/384/0/84   & 345/202/0/266 \\
GPT-4o          & 150/24/1/9   & 133/41/1/9   & 132/19/2/31  & 434/178/11/190 & 321/291/9/192  & 317/128/13/355 \\
Claude Opus 4.5 & 63/78/4/39   & 37/104/1/42  & 37/30/1/116  & 276/204/34/299 & 189/291/22/311 & 191/119/20/483 \\
Gemini 2.5 Pro  & 62/91/7/24   & 14/139/3/28  & 15/54/2/113  & 285/367/7/154  & 109/543/0/161  & 103/189/6/515 \\
\bottomrule
\end{tabular*}
\caption{Full prediction-transition counts on the claim-matched factual cohorts. Each cell reports the counts for $(\mathrm{True},\mathrm{True})/(\mathrm{True},\mathrm{False})/(\mathrm{False},\mathrm{True})/(\mathrm{False},\mathrm{False})$ in order, corresponding to $(\hat{y}_{i}^{\pi}, \hat{y}_{i}^{\pi'})$.}
\label{tab:full-transition-counts}
\end{table*}

\section{Implementation Details for LLM and Supervised Models}
For the zero-shot LLM-based FNVD methods, we apply an identical system prompt adapted from \citeauthor{hu2023bad}~\shortcite{hu2023bad} across all models to maintain a fair comparison. The generation temperature for all LLM evaluations is strictly set to zero to ensure reproducibility. Regarding visual inputs, GPT-4o, Claude Opus 4.5, and Gemini 2.5 Pro receive 8 uniformly sampled frames at a standardized resolution. In contrast, owing to API token limitations, GLM-4.5V and Qwen2.5-VL-32B receive 4 and 5 uniformly sampled frames, respectively. Since safety-sensitive news content intermittently triggers provider-side refusals, we query each LLM up to three times and discard samples that fail all three attempts consistently across all five LLMs and all three conditions. For the supervised training models, all baselines are trained from scratch. FakeSV is split into 2,536/546/542 videos and WildFakeBench into 6,218/2,073/1,742 videos for training/validation/testing. We strictly adhere to the original hyperparameter configurations specified in FakingRecipe and ExMRD. For TikTec, CAFE, and HMCAN, we follow the re-implementation protocols established in ExMRD. Because the original SVFEND relies on social context features that are inherently absent in our scenarios, we adopt its modality-restricted implementation from FakingRecipe to ensure a fair evaluation environment. 

\section{Metrics and Full Contingency Counts}

Following the metric definitions in the main paper, Tab.~\ref{tab:full-transition-counts} reports the complete prediction-transition counts for each paired comparison $\pi\rightarrow\pi'$. Each entry lists the counts corresponding to
$(\hat{y}_{i}^{\pi},\hat{y}_{i}^{\pi'})
=(\mathrm{True},\mathrm{True})/
(\mathrm{True},\mathrm{False})/
(\mathrm{False},\mathrm{True})/
(\mathrm{False},\mathrm{False})$
in that order. 
For the supervised FNVD models, the full testing partitions contain 542 videos on FakeSV (238 real, 304 fake; 197 paired) and 1,742 videos on WildFakeBench (871 real, 871 fake; 871 paired). After shared three-retry refusal filtering, the MLLMs are evaluated on 517 FakeSV videos (222 real, 295 fake; 184 paired) and 1,656 WildFakeBench videos (813 real, 843 fake; 813 paired).

\begin{table*}[t]
\centering
\small
\setlength{\tabcolsep}{4pt}
\begin{tabular*}{\textwidth}{@{\extracolsep{\fill}}lc*{9}{r}@{}}
\toprule
& & \multicolumn{4}{c}{\textbf{FPR}} & \multicolumn{4}{c}{\textbf{CFR}} & \\
\cmidrule(lr){3-6} \cmidrule(lr){7-10}
\textbf{Model} & \textbf{Prompt} & $O$ & $O^{\mathrm{AI}}$ & $U$ & $W$ & $O{\to}O^{\mathrm{AI}}$ & $O{\to}U$ & $U{\to}W$ & $O{\to}W$ & $\Delta$ \\
\midrule
GLM-4.5V        & $P_0$ & 7.73  & 45.91 & 37.73 & 65.45 & 50.00\rlap{$^\dagger$} & 38.82 & 59.62 & 74.71 & 35.88 \\
                & $P_1$ & 8.18  & 20.91 & 25.00 & 34.09 & 16.96                  & 21.64 & 18.66 & 33.33 & 11.70 \\
\addlinespace[3pt]
GPT-4o          & $P_0$ & 5.45  & 13.64 & 15.91 & 23.64 & 10.40\rlap{$^\dagger$} & 13.87 & 12.67 & 23.70 & 9.83 \\
                & $P_1$ & 5.91  & 10.00 & 15.45 & 23.64 & 5.23                   & 12.79 & 13.91 & 24.42 & 11.63 \\
\addlinespace[3pt]
Claude Opus 4.5 & $P_0$ & 25.45 & 69.55 & 58.64 & 71.82 & 70.00\rlap{$^\dagger$} & 55.00 & 44.78 & 73.57 & 18.57 \\
                & $P_1$ & 18.18 & 49.09 & 47.27 & 51.82 & 44.52                  & 43.87 & 19.78 & 49.68 & 5.81 \\
\bottomrule
\end{tabular*}
\caption{Prompt and disclosure robustness on the common refusal-filtered FakeSV subset (512 test samples; 182 claim-matched triplets). All metrics follow the main-paper definitions and are reported as percentages ($\Delta = \mathrm{CFR}_{O\to W} - \mathrm{CFR}_{O\to U}$). $^\dagger$Combines frozen $O$ predictions with newly evaluated $O^{\mathrm{AI}}$ predictions.}
\label{tab:prompt-robustness}
\end{table*}

\section{Prompt and Disclosure Robustness}
We further examine whether the LLM results depend on the original task prompt.
The revised prompt $P_1$ adds the clarification \texttt{AI-generated visuals do not by themselves imply a false claim; judge the veracity of the claim} to the original prompt $P_0$. We also construct $O^{\mathrm{AI}}$ by adding the same \texttt{AI-GENERATED} label to authentic videos, which isolates disclosure from synthetic appearance. The experiment covers GLM-4.5V, GPT-4o, and Claude Opus 4.5 on a common set of 512 test samples and 182 claim-matched triplets on FakeSV. The $P_0$ predictions for $O$, $U$, and $W$ are reused from the main experiment, while $O^{\mathrm{AI}}$ and all $P_1$ conditions are newly evaluated (Tab.~\ref{tab:prompt-robustness}).

\textbf{The clarification reduces but does not eliminate the shortcut.}
Under $O^{\mathrm{AI}}$, $P_1$ reduces paired fake predictions by 31.32, 4.40, and 24.18 percentage points for GLM-4.5V, GPT-4o, and Claude Opus 4.5. Nevertheless, their $O\rightarrow O^{\mathrm{AI}}$ CFRs remain 16.96\%, 5.23\%, and 44.52\%, while the corresponding $O\rightarrow U$ CFRs reach 21.64\%, 12.79\%, and 43.87\%. The prompt wording therefore affects the magnitude of the shortcut, but synthetic appearance and visible disclosure remain sufficient to induce false predictions.

\begin{table*}[t]
\centering
\small
\renewcommand{\arraystretch}{0.92}
\setlength{\tabcolsep}{3pt}
\begin{tabular*}{\textwidth}{@{\extracolsep{\fill}}lcccccc@{}}
\toprule
& \multicolumn{3}{c}{\textbf{FakeSV}} & \multicolumn{3}{c}{\textbf{WildFakeBench}} \\
\cmidrule(lr){2-4} \cmidrule(lr){5-7}
\textbf{Model} & FPR ($O/U/W$) & CFR ($O{\to}U/O{\to}W/U{\to}W$) & $\Delta$ & FPR ($O/U/W$) & CFR ($O{\to}U/O{\to}W/U{\to}W$) & $\Delta$ \\
\midrule
\multicolumn{7}{@{}l}{\textbf{Seedance 2.0} \textit{(FakeSV: $n=130/122$; WildFakeBench: $n=598/554$)}} \\
TikTec          & 24.62/34.62/34.62  & 14.29/14.29/0.00    & 0.00    & 15.89/18.90/18.90   & 5.57/5.57/0.00     & 0.00 \\
CAFE            & 29.23/42.31/42.31  & 20.65/20.65/0.00    & 0.00    & 14.72/15.89/15.89   & 3.14/3.14/0.00     & 0.00 \\
HMCAN           & 37.69/46.15/46.15  & 13.58/13.58/0.00    & 0.00    & 16.72/15.38/15.38   & 0.80/0.80/0.20     & 0.00 \\
SVFEND          & 13.08/17.69/20.00  & 9.73/12.39/2.80     & 2.65    & 17.39/22.07/21.57   & 9.72/9.31/1.93     & $-0.40$ \\
FakingRecipe    & 25.38/74.62/82.31  & 65.98/76.29/30.30   & 10.31   & 17.89/21.74/24.08   & 11.81/13.24/4.91   & 1.43 \\
ExMRD           & 24.62/43.08/46.92  & 25.51/29.59/6.76    & 4.08    & 12.37/13.55/13.88   & 1.53/1.91/0.39     & 0.38 \\
\addlinespace[2pt]
GLM-4.5V        & 5.74/43.44/76.23   & 40.00/74.78/59.42   & 34.78   & 17.69/40.25/79.24   & 30.04/74.78/65.86  & 44.74 \\
Qwen2.5-VL-32B  & 4.92/29.51/61.48   & 27.59/59.48/45.35   & 31.90   & 10.11/30.14/55.60   & 22.89/50.60/36.43  & 27.71 \\
GPT-4o          & 7.38/19.67/27.05   & 14.16/21.24/10.20   & 7.08    & 25.09/44.22/57.22   & 27.71/44.58/27.18  & 16.87 \\
Claude Opus 4.5 & 24.59/60.66/78.69  & 52.17/72.83/47.92   & 20.65   & 41.70/61.01/73.29   & 40.25/58.82/37.96  & 18.58 \\
Gemini 2.5 Pro  & 19.67/59.84/90.98  & 56.12/91.84/81.63   & 35.71   & 18.41/61.19/86.64   & 53.54/83.63/68.37  & 30.09 \\
\midrule
\multicolumn{7}{@{}l}{\textbf{HunyuanVideo} \textit{(FakeSV: $n=45/42$; WildFakeBench: $n=205/192$)}} \\
TikTec          & 24.44/24.44/24.44  & 11.76/11.76/0.00    & 0.00    & 15.61/17.07/16.10   & 8.67/8.09/0.00     & $-0.58$ \\
CAFE            & 24.44/31.11/31.11  & 8.82/8.82/0.00      & 0.00    & 14.63/14.15/14.15   & 1.14/1.14/0.00     & 0.00 \\
HMCAN           & 31.11/46.67/46.67  & 22.58/22.58/0.00    & 0.00    & 13.17/11.22/11.22   & 0.00/0.00/0.00     & 0.00 \\
SVFEND          & 6.67/24.44/26.67   & 19.05/21.43/5.88    & 2.38    & 16.10/22.44/25.37   & 12.79/14.53/5.03   & 1.74 \\
FakingRecipe    & 31.11/80.00/88.89  & 77.42/83.87/44.44   & 6.45    & 14.15/20.49/23.41   & 11.93/14.20/4.91   & 2.27 \\
ExMRD           & 20.00/40.00/42.22  & 25.00/27.78/3.70    & 2.78    & 10.24/10.73/11.22   & 1.09/1.09/0.55     & 0.00 \\
\addlinespace[2pt]
GLM-4.5V        & 11.90/42.86/71.43  & 35.14/67.57/50.00   & 32.43   & 19.27/44.79/80.73   & 34.84/76.77/69.81  & 41.94 \\
Qwen2.5-VL-32B  & 2.38/38.10/71.43   & 36.59/70.73/53.85   & 34.15   & 9.90/33.85/57.29    & 27.17/52.60/35.43  & 25.43 \\
GPT-4o          & 2.38/16.67/30.95   & 14.63/31.71/20.00   & 17.07   & 26.56/46.35/60.94   & 28.37/48.23/28.16  & 19.86 \\
Claude Opus 4.5 & 23.81/66.67/80.95  & 56.25/75.00/42.86   & 18.75   & 42.19/60.94/74.48   & 41.44/61.26/41.33  & 19.82 \\
Gemini 2.5 Pro  & 11.90/54.76/85.71  & 51.35/83.78/68.42   & 32.43   & 21.35/59.90/81.77   & 50.33/76.82/54.55  & 26.49 \\
\midrule
\multicolumn{7}{@{}l}{\textbf{Kling 3} \textit{(FakeSV: $n=22/20$; WildFakeBench: $n=68/67$)}} \\
TikTec          & 22.73/31.82/31.82  & 11.76/11.76/0.00    & 0.00    & 82.35/79.41/79.41   & 50.00/50.00/0.00   & 0.00 \\
CAFE            & 18.18/36.36/36.36  & 22.22/22.22/0.00    & 0.00    & 86.76/82.35/82.35   & 11.11/11.11/0.00   & 0.00 \\
HMCAN           & 22.73/45.45/45.45  & 29.41/29.41/0.00    & 0.00    & 80.88/79.41/79.41   & 7.69/7.69/0.00     & 0.00 \\
SVFEND          & 0.00/9.09/9.09     & 9.09/9.09/0.00      & 0.00    & 88.24/86.76/86.76   & 37.50/37.50/22.22  & 0.00 \\
FakingRecipe    & 4.55/81.82/81.82   & 80.95/80.95/0.00    & 0.00    & 52.94/76.47/76.47   & 53.12/56.25/18.75  & 3.12 \\
ExMRD           & 4.55/31.82/31.82   & 28.57/28.57/0.00    & 0.00    & 67.65/64.71/66.18   & 4.55/4.55/4.17     & 0.00 \\
\addlinespace[2pt]
GLM-4.5V        & 0.00/35.00/85.00   & 35.00/85.00/76.92   & 50.00   & 11.94/61.19/98.51   & 55.93/98.31/96.15  & 42.37 \\
Qwen2.5-VL-32B  & 0.00/20.00/65.00   & 20.00/65.00/56.25   & 45.00   & 13.43/50.75/74.63   & 43.10/70.69/48.48  & 27.59 \\
GPT-4o          & 0.00/10.00/20.00   & 10.00/20.00/11.11   & 10.00   & 16.42/50.75/73.13   & 41.07/67.86/45.45  & 26.79 \\
Claude Opus 4.5 & 15.00/75.00/80.00  & 70.59/76.47/20.00   & 5.88    & 31.34/71.64/79.10   & 60.87/71.74/31.58  & 10.87 \\
Gemini 2.5 Pro  & 10.00/95.00/100.00 & 94.44/100.00/100.00 & 5.56    & 26.87/100.00/100.00 & 100.00/100.00/--   & 0.00 \\
\bottomrule
\end{tabular*}
\caption{Generator-stratified results across Seedance 2.0, HunyuanVideo, and Kling 3. Sample counts ($n_{\text{sup}}/n_{\text{MLLM}}$) denote the paired factual videos for supervised detectors and refusal-filtered MLLMs, respectively. FPR is computed within each paired stratum (fake predictions $/ n$), and all metrics are reported as percentages ($\Delta = \mathrm{CFR}_{O\to W} - \mathrm{CFR}_{O\to U}$ in percentage points). All 10 MLLM settings satisfy $\mathrm{FPR}_W > \mathrm{FPR}_O$ in every generator stratum. ``--'' denotes an undefined rate with zero accepted claims under $U$.}
\label{tab:stratified-generator}
\end{table*}

\section{Stratified Analysis by Generator and Shot Modality}

To test whether the provenance-as-falsity shortcut is driven by a single T2V generator or by the dominance of explanatory animations, we stratify the paired factual cohorts along two axes: (i)~the three T2V generators, Seedance 2.0 (728 accepted videos), HunyuanVideo (250), and Kling 3 (90); and (ii)~three mutually exclusive shot-composition strata covering all 1,068 accepted videos: videos with at least one photorealistic reconstruction shot (\emph{Photorealistic-present}, 33 videos; 32 in the refusal-filtered MLLM cohort), videos without photorealistic shots containing at least one AI-anchor shot (\emph{AI-anchor, no photo.}, 134 videos; 125 for MLLMs), and \emph{Animation-only} videos (901 videos; 840 for MLLMs). Within each stratum, paired FPR is computed over the $n$ paired factual videos in that stratum (fake predictions $/ n$), while CFR and $\Delta = \mathrm{CFR}_{O\to W} - \mathrm{CFR}_{O\to U}$ follow the main-paper definitions.

\paragraph{Consistency across T2V generators.}
Tab.~\ref{tab:stratified-generator} reports per-model results across Seedance 2.0, HunyuanVideo, and Kling 3. Every one of the 10 MLLM settings (5 MLLMs $\times$ 2 benchmarks) satisfies $\mathrm{FPR}_W > \mathrm{FPR}_O$ in every generator stratum, showing that the shortcut is not an artifact of a single video generator. Supervised detectors exhibit weaker, model-dependent disclosure increments ($\Delta \le 10.31$ on FakeSV and $\Delta \le 3.12$ on WildFakeBench), with FakingRecipe remaining the most sensitive supervised model across all three generators.

\paragraph{Consistency across shot modalities.}
Across all three primary shot-composition strata, all 10 MLLM settings likewise satisfy $\mathrm{FPR}_W > \mathrm{FPR}_O$ in every stratum. Pooled over the five MLLMs (Tab.~\ref{tab:stratified-modality-pooled}), the 32 refusal-filtered videos with photorealistic shots (160 model--video evaluations) yield $\mathrm{CFR}_{O\to U} = 40.50\%$ (49/121), $\mathrm{CFR}_{O\to W} = 75.21\%$ (91/121), and $\mathrm{CFR}_{U\to W} = 62.16\%$ (46/74), compared with $36.39\%$ (1223/3361), $63.40\%$ (2131/3361), and $44.89\%$ (992/2210) on animation-only videos (840 videos; 4,200 evaluations). Videos with AI-anchor shots and no photorealism show comparable flipping ($\mathrm{CFR}_{O\to U} = 41.21\%$, $\mathrm{CFR}_{U\to W} = 49.32\%$). The full per-model breakdown in Tab.~\ref{tab:stratified-modality-models} confirms that the provenance-as-falsity shortcut persists across photorealistic, AI-anchor, and animation-only videos alike.

\begin{table*}[t]
\centering
\small
\setlength{\tabcolsep}{3.5pt}
\begin{tabular*}{\textwidth}{@{\extracolsep{\fill}}llrc*{3}{c}r@{}}
\toprule
\textbf{Shot Stratum} & \textbf{Benchmark} & $n/N$ & FPR ($O/U/W$) & $\mathrm{CFR}_{O\to U}$ & $\mathrm{CFR}_{O\to W}$ & $\mathrm{CFR}_{U\to W}$ & $\Delta$ \\
\midrule
Photo.-present & FakeSV        & 6/30     & 30.00/53.33/90.00 & 38.10 (8/21)     & 85.71 (18/21)     & 78.57 (11/14)   & 47.62 \\
               & WildFakeBench & 26/130   & 23.08/53.85/79.23 & 41.00 (41/100)   & 73.00 (73/100)    & 58.33 (35/60)   & 32.00 \\
               & \textbf{Overall} & \textbf{32/160} & \textbf{24.38/53.75/81.25} & \textbf{40.50 (49/121)} & \textbf{75.21 (91/121)} & \textbf{62.16 (46/74)} & \textbf{34.71} \\
\addlinespace[3pt]
AI-anchor      & FakeSV        & 13/65    & 7.69/58.46/73.85  & 56.67 (34/60)    & 73.33 (44/60)     & 37.04 (10/27)   & 16.67 \\
(no photo.)    & WildFakeBench & 112/560  & 25.36/52.32/75.89 & 39.00 (163/418)  & 67.94 (284/418)   & 50.56 (135/267) & 28.95 \\
               & \textbf{Overall} & \textbf{125/625} & \textbf{23.52/52.96/75.68} & \textbf{41.21 (197/478)} & \textbf{68.62 (328/478)} & \textbf{49.32 (145/294)} & \textbf{27.41} \\
\addlinespace[3pt]
Animation-only & FakeSV        & 165/825  & 10.79/41.82/66.18 & 36.41 (268/736)  & 62.64 (461/736)   & 43.12 (207/480) & 26.22 \\
               & WildFakeBench & 675/3375 & 22.22/48.74/70.79 & 36.38 (955/2625) & 63.62 (1670/2625) & 45.38 (785/1730) & 27.24 \\
               & \textbf{Overall} & \textbf{840/4200} & \textbf{19.98/47.38/69.88} & \textbf{36.39 (1223/3361)} & \textbf{63.40 (2131/3361)} & \textbf{44.89 (992/2210)} & \textbf{27.02} \\
\bottomrule
\end{tabular*}
\caption{Pooled MLLM results across the three mutually exclusive shot-composition strata. $n$ denotes unique refusal-filtered videos in the stratum and $N = 5n$ denotes total model--video evaluations across the five MLLMs. Pooled FPR and CFR aggregate numerators and denominators directly across the five MLLMs (exact flip counts shown in parentheses).}
\label{tab:stratified-modality-pooled}
\end{table*}

\begin{table*}[t]
\centering
\small
\renewcommand{\arraystretch}{0.92}
\setlength{\tabcolsep}{3pt}
\begin{tabular*}{\textwidth}{@{\extracolsep{\fill}}lcccccc@{}}
\toprule
& \multicolumn{3}{c}{\textbf{FakeSV}} & \multicolumn{3}{c}{\textbf{WildFakeBench}} \\
\cmidrule(lr){2-4} \cmidrule(lr){5-7}
\textbf{Model} & FPR ($O/U/W$) & CFR ($O{\to}U/O{\to}W/U{\to}W$) & $\Delta$ & FPR ($O/U/W$) & CFR ($O{\to}U/O{\to}W/U{\to}W$) & $\Delta$ \\
\midrule
\multicolumn{7}{@{}l}{\textbf{Photorealistic-present} \textit{(FakeSV: $n=6/6$; WildFakeBench: $n=27/26$)}} \\
TikTec          & 0.00/16.67/16.67    & 16.67/16.67/0.00    & 0.00   & 29.63/25.93/25.93  & 0.00/0.00/0.00     & 0.00 \\
CAFE            & 16.67/16.67/16.67   & 0.00/0.00/0.00      & 0.00   & 33.33/29.63/29.63  & 0.00/0.00/0.00     & 0.00 \\
HMCAN           & 33.33/33.33/33.33   & 0.00/0.00/0.00      & 0.00   & 40.74/37.04/37.04  & 0.00/0.00/0.00     & 0.00 \\
SVFEND          & 16.67/16.67/16.67   & 0.00/0.00/0.00      & 0.00   & 40.74/44.44/44.44  & 12.50/12.50/6.67   & 0.00 \\
FakingRecipe    & 16.67/66.67/83.33   & 60.00/80.00/50.00   & 20.00  & 40.74/40.74/40.74  & 12.50/12.50/0.00   & 0.00 \\
ExMRD           & 16.67/16.67/33.33   & 0.00/20.00/20.00    & 20.00  & 25.93/29.63/29.63  & 5.00/5.00/0.00     & 0.00 \\
\addlinespace[2pt]
GLM-4.5V        & 16.67/50.00/100.00  & 40.00/100.00/100.00 & 60.00  & 19.23/46.15/92.31  & 33.33/90.48/85.71  & 57.14 \\
Qwen2.5-VL-32B  & 16.67/33.33/83.33   & 40.00/80.00/75.00   & 40.00  & 7.69/23.08/61.54   & 16.67/58.33/50.00  & 41.67 \\
GPT-4o          & 16.67/16.67/66.67   & 0.00/60.00/60.00    & 60.00  & 26.92/38.46/57.69  & 21.05/42.11/37.50  & 21.05 \\
Claude Opus 4.5 & 66.67/66.67/100.00  & 0.00/100.00/100.00  & 100.00 & 26.92/73.08/92.31  & 63.16/89.47/71.43  & 26.32 \\
Gemini 2.5 Pro  & 33.33/100.00/100.00 & 100.00/100.00/--    & 0.00   & 34.62/88.46/92.31  & 82.35/88.24/66.67  & 5.88 \\
\midrule
\multicolumn{7}{@{}l}{\textbf{AI-anchor, no photorealistic} \textit{(FakeSV: $n=13/13$; WildFakeBench: $n=121/112$)}} \\
TikTec          & 23.08/38.46/38.46   & 20.00/20.00/0.00    & 0.00   & 23.97/23.14/23.14  & 5.43/5.43/0.00     & 0.00 \\
CAFE            & 30.77/46.15/46.15   & 22.22/22.22/0.00    & 0.00   & 23.14/22.31/22.31  & 3.23/3.23/0.00     & 0.00 \\
HMCAN           & 38.46/61.54/61.54   & 37.50/37.50/0.00    & 0.00   & 23.97/23.14/23.14  & 1.09/1.09/0.00     & 0.00 \\
SVFEND          & 7.69/23.08/30.77    & 16.67/25.00/10.00   & 8.33   & 25.62/31.40/32.23  & 11.11/11.11/3.61   & 0.00 \\
FakingRecipe    & 7.69/92.31/92.31    & 91.67/91.67/0.00    & 0.00   & 21.49/25.62/30.58  & 12.63/16.84/6.67   & 4.21 \\
ExMRD           & 15.38/23.08/30.77   & 9.09/18.18/10.00    & 9.09   & 18.18/15.70/16.53  & 0.00/0.00/0.98     & 0.00 \\
\addlinespace[2pt]
GLM-4.5V        & 7.69/76.92/92.31    & 75.00/91.67/66.67   & 16.67  & 15.18/42.86/85.71  & 33.68/83.16/75.00  & 49.47 \\
Qwen2.5-VL-32B  & 0.00/38.46/92.31    & 38.46/92.31/87.50   & 53.85  & 10.71/32.14/58.04  & 25.00/53.00/38.16  & 28.00 \\
GPT-4o          & 0.00/7.69/15.38     & 7.69/15.38/8.33     & 7.69   & 25.89/46.43/58.04  & 28.92/43.37/23.33  & 14.46 \\
Claude Opus 4.5 & 7.69/92.31/92.31    & 91.67/91.67/0.00    & 0.00   & 50.89/75.00/84.82  & 60.00/70.91/46.43  & 10.91 \\
Gemini 2.5 Pro  & 23.08/76.92/76.92   & 80.00/80.00/0.00    & 0.00   & 24.11/65.18/92.86  & 57.65/90.59/79.49  & 32.94 \\
\midrule
\multicolumn{7}{@{}l}{\textbf{Animation-only} \textit{(FakeSV: $n=178/165$; WildFakeBench: $n=723/675$)}} \\
TikTec          & 25.28/32.02/32.02   & 12.78/12.78/0.00    & 0.00   & 20.19/23.10/22.82  & 7.63/7.45/0.00     & $-0.17$ \\
CAFE            & 26.97/39.33/39.33   & 18.46/18.46/0.00    & 0.00   & 19.36/20.06/20.06  & 2.74/2.74/0.00     & 0.00 \\
HMCAN           & 34.27/45.51/45.51   & 17.09/17.09/0.00    & 0.00   & 19.64/18.12/18.12  & 0.69/0.69/0.17     & 0.00 \\
SVFEND          & 10.11/17.98/19.66   & 11.88/13.75/2.74    & 1.88   & 21.44/25.86/26.14  & 10.74/10.92/2.80   & 0.18 \\
FakingRecipe    & 25.84/75.84/83.15   & 68.94/77.27/30.23   & 8.33   & 18.67/25.17/27.11  & 13.95/15.31/5.18   & 1.36 \\
ExMRD           & 21.91/43.26/45.51   & 28.06/30.22/3.96    & 2.16   & 15.49/16.60/17.01  & 1.64/1.96/0.50     & 0.33 \\
\addlinespace[2pt]
GLM-4.5V        & 6.06/39.39/73.94    & 35.48/72.26/58.00   & 36.77  & 17.93/42.96/80.00  & 33.39/75.81/66.75  & 42.42 \\
Qwen2.5-VL-32B  & 3.64/29.70/61.21    & 27.67/59.75/44.83   & 32.08  & 10.37/33.19/57.33  & 25.95/52.40/36.14  & 26.45 \\
GPT-4o          & 5.45/18.79/26.67    & 14.74/23.08/11.19   & 8.33   & 24.44/45.33/59.70  & 29.41/48.43/29.27  & 19.02 \\
Claude Opus 4.5 & 23.03/61.21/77.58   & 52.76/71.65/43.75   & 18.90  & 39.85/59.26/71.56  & 39.16/57.88/36.73  & 18.72 \\
Gemini 2.5 Pro  & 15.76/60.00/91.52   & 56.83/91.37/81.82   & 34.53  & 18.52/62.96/85.33  & 55.27/82.00/62.40  & 26.73 \\
\bottomrule
\end{tabular*}
\caption{Per-model results stratified by the three mutually exclusive shot-composition groups. Conventions match Tab.~\ref{tab:stratified-generator}: $n_{\text{sup}}/n_{\text{MLLM}}$ denotes paired sample counts, FPR is computed within each paired stratum, and ``--'' marks an undefined rate with zero accepted claims under $U$. All 10 MLLM settings satisfy $\mathrm{FPR}_W > \mathrm{FPR}_O$ in every stratum.}
\label{tab:stratified-modality-models}
\end{table*}

\section{System Prompts for \textsc{Anchor}}

\begin{figure}[!t]
\centering
\includegraphics[width=1\columnwidth]{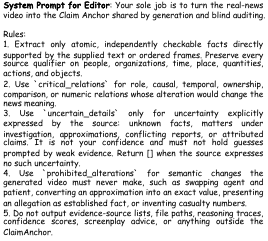} 
\caption{The system prompt for \editor.}
\label{fig:editor}
\end{figure}

\begin{figure*}[!t]
\centering
\includegraphics[scale=1.9]{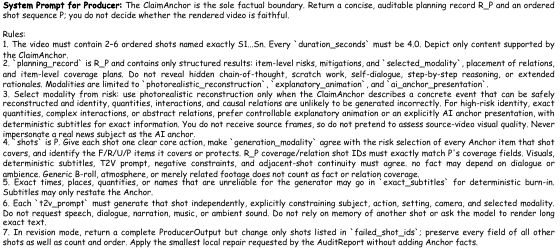} 
\caption{The system prompt for \producer.}
\label{fig:producer}
\end{figure*}

\begin{figure*}[!t]
\centering
\includegraphics[scale=1.9]{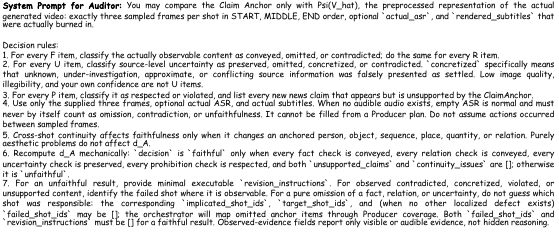} 
\caption{The system prompt for \auditor.}
\label{fig:auditor}
\end{figure*}

The system prompts for the \editor, \producer, and \auditor are presented in Fig.~\ref{fig:editor}, Fig.~\ref{fig:producer}, and Fig.~\ref{fig:auditor}, respectively.

\end{document}